\pdfoutput=1
\documentclass[journal]{IEEEtran}
\ifdefined\pdfsuppressptexinfo \pdfsuppressptexinfo=-1 \fi
\PassOptionsToPackage{hyphens}{url}
\usepackage{cite}
\usepackage{amsmath,amssymb,amsfonts}
\usepackage{amsthm}
\usepackage{graphicx}
\usepackage{textcomp}
\usepackage[dvipsnames,table,xcdraw]{xcolor}
\usepackage{colortbl}
\usepackage{multirow}
\usepackage{array}
\usepackage{makecell}
\usepackage{booktabs}
\usepackage{tabularx}
\usepackage{fontawesome5}
\usepackage{nicematrix}
\usepackage{xspace}
\usepackage{pifont}
\usepackage{tcolorbox}
\usepackage[hidelinks]{hyperref}
\hypersetup{pdftitle={Self-Improving AI Agents on Heterogeneous Edge-Cloud Hardware: Fundamentals, Framework, and Case Study},
            pdfauthor={Beining Wu, Zihao Ding, Jun Huang}}
\usepackage{cleveref}

\newcommand{\sys}{\textbf{\texttt{TIERFLOW}}\xspace}
\newcommand{\sysfull}{\textbf{\texttt{TIERFLOW}} (\underline{\textbf{T}}win-\underline{\textbf{I}}nformed \underline{\textbf{E}}xecution-aware \underline{\textbf{R}}einforcement learning with \underline{\textbf{F}}rozen-grid \underline{\textbf{L}}ow-bit \underline{\textbf{O}}nline \underline{\textbf{W}}eight delivery)\xspace}

\newif\ifrevmark \revmarkfalse
\newcommand{\rev}[1]{\ifrevmark\textcolor{blue}{#1}\else#1\fi}

\theoremstyle{remark}

\colorlet{phaseI}{rgb:red!2,65;green!30,60;blue!20,125}
\colorlet{phaseII}{rgb:red!2,65;green!30,90;blue!20,125}
\colorlet{phaseIII}{rgb:red!60,100;green!20,90;blue!30,125}

\definecolor{deepred}{rgb}{0.6,0,0}
\definecolor{crystalblue}{rgb}{0.20,0.40,0.80}

\definecolor{darkgreen}{RGB}{0, 181, 18}
\definecolor{darkred}{RGB}{252, 90, 90}

\definecolor{DeltaBg}{HTML}{D4F2D7}   %
\definecolor{SearchBg}{HTML}{C2E6F5}  %
\definecolor{AgenticBg}{HTML}{F5C2CC} %
\definecolor{MathBg}{HTML}{E6D4F2}    %
\definecolor{ScienceBg}{HTML}{FBE0BC} %

\newcommand{\ChurnCodes}{9.1\%\xspace}
\newcommand{\FrozenFlips}{0.05\%\xspace}
\newcommand{\ChurnKL}{0.71\xspace}

\newcommand{\SameLagSpread}{2.4$\times$\xspace}
\newcommand{\FmtShare}{19\%\xspace}
\newcommand{\FmtLag}{16\xspace}
\newcommand{\TwinGap}{10.8$\times$\xspace}
\newcommand{\CrossBase}{4.1$\times$\xspace}

\newcommand{\OrinLag}{84$\times$\xspace}
\newcommand{\AirtimeSave}{47.3$\times$\xspace}
\newcommand{\AirtimeSaveHot}{22$\times$\xspace}

\newcommand{\AdapterEvery}{19\xspace}
\newcommand{\SuccGain}{5.6 percentage points\xspace}
\newcommand{\SuccGainCI}{3.2 to 7.9 points\xspace}
\newcommand{\SuccTierflow}{61.7\%\xspace}
\newcommand{\ESSBand}{98\%\xspace}
\newcommand{\ESSBandBase}{43\%\xspace}
\newcommand{\NativeGain}{1.6$\times$\xspace}

\newcommand{\NoTwinLoss}{4.9 points\xspace}

\newcommand{\NoCtrlBytes}{18$\times$\xspace}
\newcommand{\NoCtrlSucc}{1.0 point\xspace}

\newcommand{\IsoRsq}{0.89\xspace}
\newcommand{\LinkRobust}{3.5 percentage points\xspace}
\newcommand{\LinkDropBase}{5.6 to 7.6 points\xspace}

\newcommand{\StepsFourH}{118\xspace}
\newcommand{\StepsSync}{6\xspace}
\newcommand{\SuccOtwo}{60.4\%\xspace}
\newcommand{\SuccOtwoHot}{56.3\%\xspace}

\newcommand{\OrinPairGap}{1.8 points\xspace}
\newcommand{\BiTierflow}{51~MB\xspace}
\newcommand{\BiUp}{37~MB\xspace}
\newcommand{\BiHot}{326~MB\xspace}
\newcommand{\BiStale}{656~MB\xspace}
\newcommand{\BiRR}{663~MB\xspace}
\newcommand{\BiSync}{8.2~GB\xspace}
\newcommand{\NoGridLoss}{1.9 points\xspace}
\newcommand{\NoGridBytes}{11$\times$\xspace}
\newcommand{\NoGridESS}{87\%\xspace}
\newcommand{\NoLaneLoss}{3.0 points\xspace}
\newcommand{\SameCadenceGain}{7.3 points\xspace}
\newcommand{\RefitChecks}{18\xspace}
\newcommand{\WtShareMin}{24\%\xspace}
\newcommand{\TierGapWt}{3.1\xspace}
\newcommand{\TierGapEq}{5.2 points\xspace}
\newcommand{\ResidShare}{0.5\%\xspace}
\newcommand{\TwinMem}{2.6 to 2.8~GB\xspace}
\newcommand{\TwinScore}{9.3~s\xspace}
\newcommand{\BFScore}{9.6~s\xspace}
\newcommand{\ExHead}{121~s\xspace}
\newcommand{\ExTfast}{19~s\xspace}
\newcommand{\ExThr}{145~s\xspace}
\newcommand{\ExStepS}{122~s\xspace}
\newcommand{\ExLive}{16~s\xspace}

\newcommand{\LimHalfBytes}{2.1$\times$\xspace}
\newcommand{\LimDoubleCut}{44\%\xspace}
\newcommand{\StepDropLive}{67~s\xspace}

\newcommand{\StepMainLive}{19~s\xspace}

\newcommand{\UplinkRange}{12 to 16~MB\xspace}

\begin{document}
\bstctlcite{IEEEexample:BSTcontrol}

\title{Self-Improving AI Agents on Heterogeneous Edge--Cloud Hardware: Fundamentals, Framework, and Case Study}

\author{Beining~Wu,~\IEEEmembership{Member,~IEEE},
        Zihao~Ding,~\IEEEmembership{Member,~IEEE},
        and~Jun~Huang,~\IEEEmembership{Senior~Member,~IEEE}%
\thanks{This work has been submitted to the IEEE for possible publication. Copyright may be transferred without notice, after which this version may no longer be accessible.}%
\thanks{Beining Wu, Zihao Ding, and Jun Huang are with the Department of Electrical Engineering and Computer Science, South Dakota State University, Brookings, SD 57007, USA. E-mails: \{Wu.Beining, Zihao.Ding\}@jacks.sdstate.edu, Jun.Huang@sdstate.edu.}}

\maketitle

\begin{abstract}
Recognizing the improvements that online self-improvement can bring to edge artificial intelligence (AI) agents, this article explores its integration with heterogeneous edge--cloud hardware, focusing on potential applications and challenges.
Online self-improvement, with its capabilities of learning from deployment experience and adapting to individual users, improves various applications when combined with edge AI, such as personal assistants on phones and computers and fleets of vehicles and robots.
Despite these promising applications, online self-improvement on heterogeneous hardware faces several challenges, such as each class of edge hardware and inference engine, called a tier, executing a different numerical copy of the same policy, learning from a family of behavior policies, as well as slow delivery of updates to low-bit tiers.
To address these challenges, we propose a precision-aware framework, termed \sysfull, to keep the policy that every tier executes close to the learner.
By keeping a twin of each tier, an exact copy of its low-bit weights, at the learner and freezing each tier's quantization grid, the framework trains on the policy each tier actually runs and ships only what has changed, which stabilizes online learning and reduces delivery time and traffic.
In a case study of self-improving multimodal agents on an edge--cloud testbed, \sys is then compared end to end with requantize-and-ship and adapter-based pipelines and achieves the highest task success on every tier with the least update traffic.
Finally, we outline open research directions for self-improving AI agents on heterogeneous hardware.
\end{abstract}


\section{Introduction}\label{sec:introduction}
The rapid development of edge artificial intelligence (AI) hardware has facilitated the deployment of AI agents on phones, computers, vehicles, and robots, so the edge has become a critical part of AI infrastructure.
Edge agents can significantly improve the responsiveness of AI services by keeping computation and user data close to their users.
So far, existing works have investigated how to deploy large models at the edge~\cite{Zhang2025MNET}.
For example, in~\cite{Lin2025COMMAG}, a 6G edge architecture for large language models was envisioned to reduce the response time, bandwidth cost, and privacy risks of cloud-only deployment.

On the other hand, with recent progress in reinforcement learning (RL) post-training, online self-improvement, as a branch of model training, has been receiving increasing attention.
In particular, online self-improvement updates a deployed model, called the policy, from the outcomes of its own actions, such as finished tasks and user corrections, so that it improves on the tasks it actually meets.
For example, DeepSeek-R1~\cite{Guo2025NATURE} learned to reason through RL from rewards on its own answers.
Also, techniques such as group relative policy optimization (GRPO) and low-rank adaptation (LoRA) can teach an agent new applications or adapt it to its user at a small training cost.
For example, in~\cite{Bai2024NEURIPS}, DigiRL was proposed to train multimodal device-control agents, which take images and text as input, through autonomous online RL, with a vision-language model judging each attempt.
Also, in~\cite{Song2026NEURIPS}, ECHO-2 was proposed for RL post-training with remote inference workers, each of which may run a slightly outdated policy within a set bound.
Besides updating its weights, a self-improving agent can also improve through what it keeps, for example by curating its on-device memory under budgets~\cite{Wu2026IPCCC}, demoting and rebuilding its memory as the memory budget changes~\cite{Wu2026ARXIVCrystalMem}, rechecking stored knowledge under an action budget~\cite{Wu2026NEURIPSWS}, routing each part of its experience into its context or its weights~\cite{Wu2026ARXIVWeights}, and keeping device and cloud experience coherent across app updates~\cite{Wu2026ARXIVREBASE}.
A review of continual learning in edge AI can be found in~\cite{Wu2026TNSE}.

When a cloud learner trains on the experience of every deployed device and ships improved policies back to the edge, edge AI services become steadily more useful~\cite{Wang2026ARXIVa}.
For instance, a phone assistant could learn the new steps of an app soon after an interface change, without waiting for the next model release.
Furthermore, the same approach could adapt in-vehicle and robot policies to the layouts, objects, and habits observed on site.
Such a loop already runs on real robot fleets~\cite{Wang2026ARXIVa}.

\definecolor{tfTeal}{HTML}{00AEBC}
\definecolor{tfTealLt}{HTML}{80D7DE}
\definecolor{tfBlueLt}{HTML}{DCEAF7}
\definecolor{tfAmber}{HTML}{F8B72D}
\definecolor{tfGray}{HTML}{B9BCBC}
\definecolor{tfInk}{HTML}{042433}
\newcommand{\tfYes}{\textcolor{tfTeal}{\faCheckCircle}}
\newcommand{\tfPart}{\textcolor{tfAmber}{\faAdjust}}
\newcommand{\tfNo}{\textcolor{tfGray}{\faTimesCircle}}

\begin{table*}[t]
\centering
\caption{How existing approaches keep the edge policy close to the learner. \rev{\tfYes~addressed: the property is a design goal of the work and is evaluated in it; \tfPart~partly: the work handles it only under the restriction named in the last column; \tfNo~not addressed: it lies outside the design.}}
\label{tab:compare}
\footnotesize
\renewcommand{\arraystretch}{1.3}
\setlength{\tabcolsep}{3.6pt}
\begin{NiceTabularX}{\textwidth}{l c *{6}{c} l X[l]}
\CodeBefore
  \rowcolor{tfTealLt!55}{3}
  \rowcolors{4-6}{tfTealLt!24}{tfTealLt!12}
  \rowcolor{tfBlueLt}{7}
  \rowcolors{8-10}{tfBlueLt!60}{tfBlueLt!30}
  \rowcolor{tfAmber!24}{11}
\Body
\toprule
\Block[l]{2-1}{\textbf{Work}} & \Block{2-1}{\textbf{Year}}
 & \Block{1-3}{\textbf{Edge setting}} & & & \Block{1-3}{\textbf{Learning and delivery}} & &
 & \Block[l]{2-1}{\textbf{Evaluated on}} & \Block[l]{2-1}{\textbf{Key idea and}\\\textbf{what is missing}} \\
\cmidrule(lr){3-5}\cmidrule(lr){6-8}
 & & \Block{}{Mixed\\formats} & \Block{}{Stale\\versions} & \Block{}{Edge\\devices}
 & \Block{}{Trains on\\what runs} & \Block{}{Ships only\\changes} & \Block{}{Drift-timed\\delivery} & & \\
\midrule
\Block[l]{1-10}{\textbf{\color{tfInk}Learner-side corrections, one execution format}} \\
IMPALA~\cite{Espeholt2018ICML} & 2018 & \tfNo & \tfYes & \tfNo & \tfPart & \tfNo & \tfNo & Games & Corrects actors' version lag; one precision for all. \\
TRIAGE~\cite{Li2026ARXIV} & 2026 & \tfNo & \tfNo & \tfNo & \tfPart & \tfNo & \tfNo & Math reasoning & Stabilizes RL in one native 4-bit float format; staleness left open. \\
SPrPO~\cite{Wang2026ARXIVb} & 2026 & \tfNo & \tfNo & \tfNo & \tfPart & \tfNo & \tfNo & Language agents & Trains under injected perturbations, a proxy for deployment. \\
\midrule
\Block[l]{1-10}{\textbf{\color{tfInk}Delivery and synchronization systems, same precision everywhere}} \\
APS~\cite{LafuenteMercado2025ARXIV} & 2025 & \tfNo & \tfYes & \tfNo & \tfNo & \tfNo & \tfYes & Discrete control & Syncs a worker once its drift passes a threshold. \\
LWD~\cite{Wang2026ARXIVa} & 2026 & \tfNo & \tfPart & \tfYes & \tfNo & \tfNo & \tfNo & Robot manipulation & Broadcasts the full policy at fixed intervals\rev{, so the lag is bounded by schedule}. \\
ECHO-2~\cite{Song2026NEURIPS} & 2026 & \tfNo & \tfYes & \tfPart & \tfNo & \tfNo & \tfPart & Math reasoning & Bounds staleness \rev{by version count}; broadcasts full weights \rev{to remote GPUs}. \\
\midrule
\textbf{\sys (ours)} & 2026 & \tfYes & \tfYes & \tfYes & \tfYes & \tfYes & \tfYes & \textbf{Multimodal agents} & \textbf{Trains on what each tier runs; ships adapters fast, patches slowly.} \\
\bottomrule
\end{NiceTabularX}
\end{table*}

Despite the numerous advantages offered by self-improving edge agents, edge--cloud online learning encounters several challenges during implementation.
The most prominent issue is numerical precision heterogeneity: each class of edge hardware and inference engine, called a tier, runs the policy in a low-bit format fixed by that hardware, which leads the learner to improve a policy no tier actually executes.
Additionally, delivery delays of minutes, coupled with the requantization of every new policy, which changes many low-bit weights for reasons unrelated to learning, pose significant barriers to keeping every tier close to the learner.
Motivated by these issues, this article provides a forward-looking study of self-improving AI agents on heterogeneous edge--cloud hardware.
\textbf{First}, we introduce the learning and delivery techniques that keep edge policies close to the learner, followed by their applications and the challenges they face on heterogeneous hardware.
To the best of the authors' knowledge, this is the first article that treats numerical precision heterogeneity as a first-class problem of edge--cloud online learning.
\textbf{Second}, to address these challenges, a precision-aware framework, termed \sysfull, is proposed.
\rev{Policy synchronization methods time full-weight updates by version lag or drift in one precision, and low-precision learning methods stabilize training for one format; \sys instead keeps a twin of every tier at the learner, freezes each tier's quantization grid so that updating the base model flips only a few codes, and times deliveries by the divergence of the executed policy.}
\textbf{Third}, to examine the framework under real conditions, a case study of self-improving multimodal agents is conducted on an edge--cloud testbed whose three edge tiers span two low-bit formats and two inference engines, and \sys is compared with conventional delivery pipelines under the same tasks and the same shared link.
Testbed results show that \sys keeps every tier close to the learner while sending fewer bytes per learner step than existing pipelines.

\section{Self-Improving AI Agents on Heterogeneous Hardware}\label{sec:fundamentals}
\begin{figure*}[t!]
\centerline{\includegraphics[width=\textwidth]{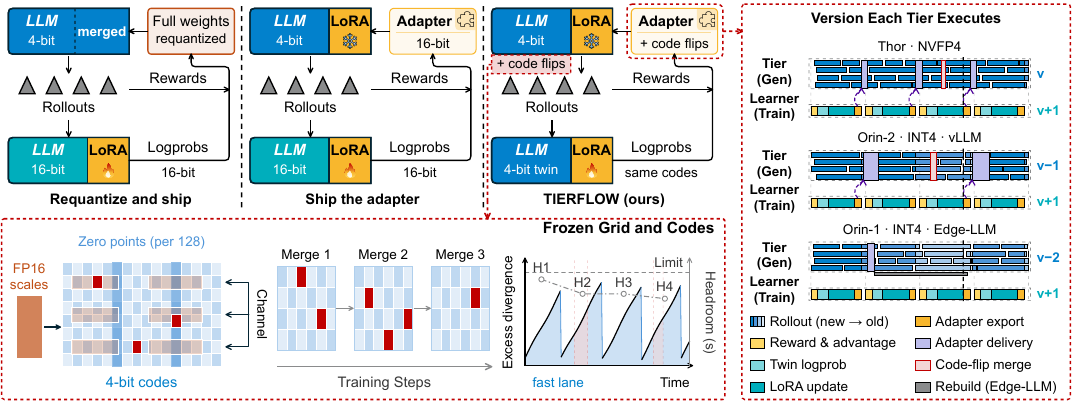}}
\caption{The schematic of self-improving AI agents on heterogeneous edge--cloud hardware. Top left: three ways to deliver a learner's update to low-bit tiers; where the learner's model (bottom block) and the executed model (top block) differ in color, the learner trains a policy that no tier runs. Bottom left: in \sys, each tier's policy is a frozen quantization grid with 4-bit codes plus an adapter; merges flip only a few codes (red), and the fast lane ships the adapter as the tier's excess divergence, i.e., its divergence from the learner beyond the part its format explains, nears the limit (dashed line); H1--H4 mark the headroom, and the shaded bands mark merges. Right: the version that each tier of our testbed executes over time (illustrative); Edge-LLM denotes TensorRT Edge-LLM.}
\label{fig:overview}
\end{figure*}
This section presents techniques for keeping an edge policy close to the learner, their applications, and the challenges they face on heterogeneous hardware.

\subsection{Learning and Delivery Techniques}\label{sec:techniques}
As an emerging practice in AI infrastructure, online self-improvement updates deployed agents from their own experience, such as task outcomes and user corrections, and unlike federated learning~\cite{Pan2025MNET}, the edge devices never train locally.
Similar to distributed RL in data centers, the techniques that keep executors, i.e., the machines running the policy, close to the learner fall into two categories, namely learner-side corrections and delivery-side synchronization.
Specifically, learner-side corrections adjust each update to the policy that actually produced the data, while delivery-side synchronization decides when and what to send to each executor.
These techniques excel in controlling staleness, that is, how far an executor's policy lags behind the newest one, and in keeping learning stable when every machine computes in the same precision.
Staleness is a close relative of the information freshness metrics of networked systems~\cite{Wu2026COMST}, such as the age of information (AoI), which has guided resource management for smart health~\cite{Wu2023ACCESS} and federated digital twins for real-time healthcare~\cite{Wu2026MNET}.

Among learner-side corrections, importance weighting can correct for executors that run older versions~\cite{Espeholt2018ICML}, while modified objectives can stabilize training on one low-bit rollout format~\cite{Li2026ARXIV} or make a policy robust to deployment perturbations~\cite{Wang2026ARXIVb}.
Drift-triggered synchronization is valuable for saving bandwidth, since an executor fetches a new policy only after it drifts too far from the learner~\cite{LafuenteMercado2025ARXIV}, and bounded staleness keeps remote executors generating data during slow broadcasts~\cite{Song2026NEURIPS}.
In a similar spirit, task-oriented communication sends only what a downstream task needs, as in collaborative perception~\cite{Fang2025JSAC}, edge video analytics~\cite{Fang2025TON}, and the shared spatial memory of multiple agents~\cite{Fang2025ARXIV}.
To provide a clear overview, Table~\ref{tab:compare} compares representative approaches of both categories: \rev{the learner-side corrections each target one execution format or a proxy for it, and the synchronization systems assume the same precision everywhere and ship full weights, so none of them handles several execution formats at once.}

Federated learning, by contrast, trains on the edge devices themselves, and a survey~\cite{Duan2023COMST} covers its combination with edge computing toward ubiquitous intelligence in 6G.
For example, wireless federated learning supports vehicular platooning with resource-aware control~\cite{Wu2026TON}, game-theoretic schemes organize collaborative learning in vehicular networks assisted by unmanned aerial vehicles (UAVs)~\cite{Ding2025IPCCC,Ding2026TAAS}, time-to-target orchestration schedules same-scene multimodal federated edge learning~\cite{Tchalla2026ARXIV}, and twin-in-the-loop planning arranges federated split learning over wireless edge networks~\cite{Ding2026JSAC}.
Multimodal and continual variants turn missing modalities into faster training~\cite{Wu2026IoTJ}, merge the encoder of each sensor only among the devices that carry it~\cite{Okolo2026ARXIV}, resolve spurious isolation in federated multimodal continual learning~\cite{Wu2026TMM}, and follow the lifecycle of the devices in mobile autonomous systems~\cite{Wu2026TMC} and planetary exploration~\cite{Wu2026ICDCS}.
Federated unlearning further removes a contribution after training: with sensitivity awareness and information freshness in mobile edge computing~\cite{Ding2026ICDCS}, for mobile autonomous systems~\cite{Ding2026MNET}, across modalities~\cite{Ding2026ARXIVEASE}, along the knowledge lineage of mutual distillation~\cite{Ding2026ARXIVHERD}, from operational symptoms in vehicular networks~\cite{Ding2026ARXIVATONE}, and for quantum data through classical shadows~\cite{Ding2026ARXIVSHADE}; a channel knowledge map built from crowdsourced uplink pilots likewise forgets faulty measurements~\cite{Ding2026ARXIVSWEEP}.
In online self-improvement, training stays at the learner, and the edge link carries experience up and policies down.

\subsection{Applications}\label{sec:applications}
As Fig.~\ref{fig:overview} shows, by incorporating these techniques, a cloud learner can improve one policy from the experience of many edge devices, while each tier executes its own low-bit copy, often several versions behind.
For clarity, two representative applications of self-improving edge agents are summarized as follows:
\begin{itemize}
\item \textbf{Personal Assistants on Phones and PCs:}
Self-improving agents can be used to operate apps on phones and personal computers through their graphical interfaces, for tasks such as booking, messaging, and form filling.
By learning from the outcome of every attempt, an assistant can master the app flows that its user relies on and complete them more often.
For instance, autonomous RL in a parallel Android environment has raised the task success of a multimodal agent well beyond training on static demonstrations~\cite{Bai2024NEURIPS}.

\item \textbf{Vehicle and Robot Fleets:}
Self-improving policies can run in vehicle cockpits and on service robots, where they learn to handle drivers and sites unseen in pre-training.
Since a fleet spans several hardware generations, from integer-only neural processors to computers with native 4-bit floating point, the same policy runs in different low-bit formats across one fleet.
For instance, a recent fleet system shows that a single generalist policy keeps improving as the experience of many robots accumulates~\cite{Wang2026ARXIVa}.
Learned control has also been studied for such fleets, for instance to plan UAV trajectories~\cite{Wu2025WASA}, including in communication systems assisted by reconfigurable intelligent surfaces~\cite{Huang2025TMC}, to plan energy-aware coverage paths for precision agriculture~\cite{Wu2025RACS}, and to regulate the outputs of multi-agent systems without a model~\cite{Wu2023MPE}.
\end{itemize}

\subsection{Existing Challenges}\label{sec:challenges}
While online self-improvement at the edge has exhibited substantial potential, running it on heterogeneous hardware also brings challenges, which we group into three domains as follows.
\begin{figure}[t!]
\centering
\includegraphics[width=\columnwidth]{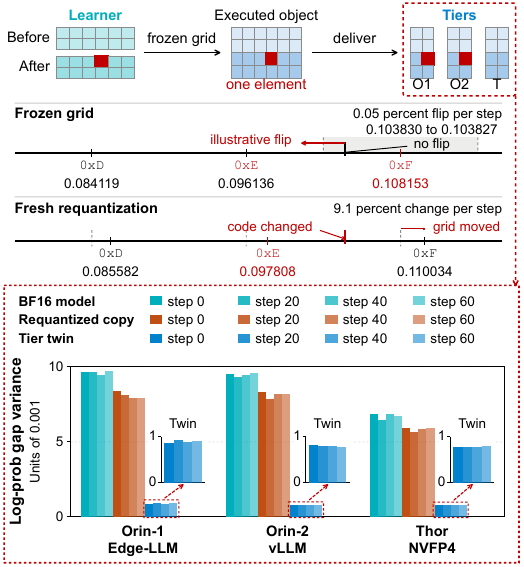}
\caption{Measured sources of mismatch on our testbed. Top: one weight in a 4-bit integer group; under the frozen grid a one-step update keeps its code (the long arrow is illustrative), whereas requantization moves the grid and changes the code. Bottom: variance of the log-probability gap between each tier's engine and three learner-side models over four policy versions, namely the 16-bit model, a fresh requantization of it, which re-derives the grid even at step 0, and the tier twin; insets zoom in on the twin. O1, O2, and T denote Orin-1, Orin-2, and Thor.}
\label{fig:mismatch}
\end{figure}
\begin{itemize}
\item \textbf{Every Tier Runs a Different Policy:}
Edge hardware fixes the numerical format of each tier, so one tier runs 4-bit integer (INT4) weights~\cite{Lin2024MLSYS}, another runs 4-bit floating-point (FP4) weights~\cite{Alvarez2025BLOG}, and the learner trains in 16-bit brain floating point (BF16).
Even with a shared adapter, the same update changes the policy differently on each tier, so the learner's policy and every executed policy differ.
For instance, on our testbed the same lag of four versions yields a divergence, i.e., the Kullback--Leibler gap between action probabilities on held-out screens, that differs by up to \SameLagSpread across formats, and the disagreement among base formats sharing one adapter grows \CrossBase from step 10 to step 60.
Moreover, forcing one shared format is no remedy, since a tier with native FP4 support decodes \NativeGain faster in FP4 than in INT4.

\item \textbf{Learning From a Family of Behavior Policies:}
Each training batch mixes trajectories from several formats and stale versions, so the learner must weigh every sample by the policy that actually produced it.
Specifically, if the learner scores these samples with its own 16-bit model, the variance of its log-probability gap to the executing engine is \TwinGap that of a twin of each tier, an exact learner-side copy of the tier's low-bit weights (bottom of Fig.~\ref{fig:mismatch}), which makes the learner's correction ratios noisier.

\item \textbf{Shipping Updates to Low-Bit Tiers:}
Delivering each update to a low-bit tier is costly, as the full policy must be requantized, transferred, and reloaded, which takes minutes on edge links.
Requantization also changes far more than the update itself: after a one-step update, \ChurnCodes of the 4-bit codes change, whereas only \FrozenFlips flip when the quantization grid, i.e., the scales and zero points that map codes to values, stays frozen (top of Fig.~\ref{fig:mismatch}).
Specifically, this churn moves the executed policy by about \ChurnKL times the change of one learning step, so the tier receives noise along with every update.
Additionally, slow delivery adds a version lag on top of the format gap: for an INT4 tier \FmtLag versions behind, the format still accounts for \FmtShare of its divergence from the learner.
\end{itemize}

\section{Precision-Aware Framework for Self-Improving AI Agents}\label{sec:framework}
\begin{figure*}[t!]
\centerline{\includegraphics[width=\textwidth]{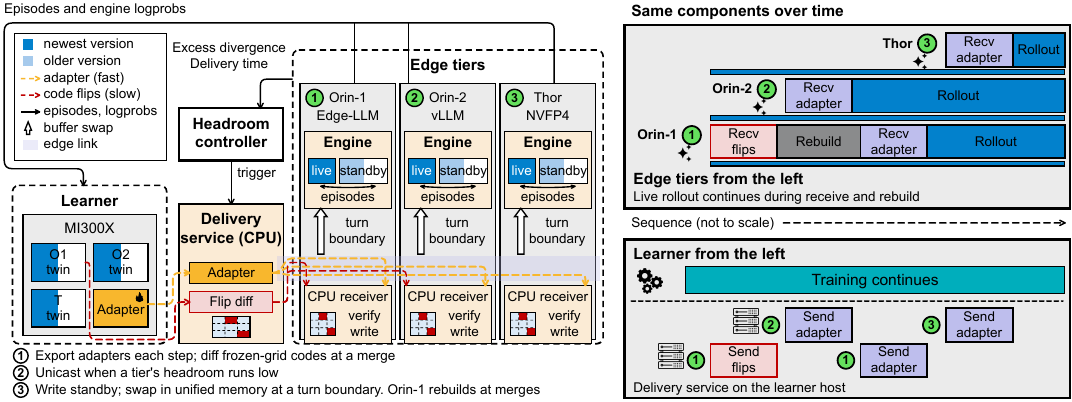}}
\caption{The framework of \sys. Left: the learner keeps a twin of each tier and exports the adapter after every step; when a tier's headroom runs low, the delivery service unicasts the adapter (fast lane) or, at a merge, the code flips on the frozen grid (slow lane), and the tier writes a standby buffer and swaps it in at a turn boundary. Right: the same components over time (not to scale); tiers receive updates at different moments while rollouts and training continue. Device labels are those of our testbed.}
\label{fig:framework}
\end{figure*}
In this section, we propose a precision-aware framework for self-improving agents to address current challenges and keep every tier close to the learner.

\subsection{Conventional Cloud-to-Edge Pipeline}\label{sec:conventional}
Continuous cloud-to-edge delivery has emerged as a promising approach to keeping edge agents up to date.
One common practice involves requantizing each new policy with the toolchain of every tier and shipping the full low-bit model.
However, shipping full low-bit models at every step is not practical due to the minutes that requantizing, transferring, and rebuilding take per tier on edge links.

As a remedy, shipping only a low-rank adapter is widely used~\cite{Hu2022ICLR}.
Adapter-based methods keep the low-bit base model fixed on each tier and change only a small adapter, so each delivery needs far fewer bytes and less time, which matters on bandwidth-limited edge links.
As illustrated in the first two columns of Fig.~\ref{fig:overview}, in both conventional pipelines the learner trains a 16-bit model, while every tier executes a different, low-bit copy of it.

However, a challenge remains with both pipelines: they optimize only the learner's 16-bit model and treat each tier's low-bit copy as the same policy.
For instance, when the same adapter is attached to an INT4 base on one tier and an FP4 base on another, the two tiers can assign clearly different probabilities to the same action, while the learner assumes that both match its own model.
This mismatch quietly turns on-policy updates into off-policy ones computed from another policy's data, which compounds as learning continues.

\subsection{The \sys Framework}\label{sec:tierflow}
In this section, we introduce \sys, a precision-aware framework for self-improving agents on heterogeneous edge--cloud hardware.
Precision awareness refers to learning and delivering in the exact numerical format that each tier executes, rather than in the learner's 16-bit format.
If a tier lags behind or its engine reports only part of the log-probabilities, it is also possible to fill in the missing values from that tier's twin.
Fig.~\ref{fig:framework} shows the proposed framework, which keeps a twin of every tier at the learner and ships updates through a fast lane and a slow lane.
Once each tier's quantization grid is frozen, the executed policy becomes a known function of the learner's parameters, so the learner trains what runs and the delivery service ships only what has changed.

\textbf{Step 1. Tier Twin Construction:}
Similar to the conventional pipeline, the first step is to quantize the learner's model into each tier's format, but \sys keeps the result at the learner as a twin.
Note that the twin and the tier's base model come from the same quantization toolchain, so the twin holds exactly the codes that the tier runs.
A twin holds the tier's frozen quantization grid, 4-bit codes, and current adapter version, and computes log-probabilities in the tier's own format, so it reproduces the tier's policy up to a small engine residual (bottom of Fig.~\ref{fig:mismatch}).
Note that the twin replaces the step in which a conventional learner recomputes old log-probabilities with its 16-bit model, so it adds no forward pass.
Since the learner may run on accelerators from another vendor, the twin decodes every code with the semantics of the edge format.

\textbf{Step 2. Per-Tier Trust-Region Learning:}
Learning against twins is important because it lets the learner compute, for every sample, the ratio between its current policy and the policy that actually produced the sample.
This process splits the ratio into a version part and an engine residual; the version part measures how far the tier lags, and the residual is small by construction.
The version part is then clipped as in standard trust-region RL, which limits how far one update may move the policy, while the residual receives a much tighter bound.
\rev{On our testbed, the residual carries \ResidShare of the variance of the full ratio and does not grow over training, so learning stability depends on the version part.}
The learner runs GRPO on the adapter alone and weights samples per tier, and it lowers the weight of a tier whose delivery cannot keep up so that this tier does not slow down learning for the others.
\rev{In our case study, every tier keeps about one third of the weight on average and at least \WtShareMin in any step.}

\textbf{Step 3. Adapter Fast Lane:}
Upon each learner step, the adapter is exported as a compact package that does not depend on the base format.
This package is then unicast to a tier once that tier's headroom runs low (Step 5).
Note that the tier writes the package into a standby buffer and swaps it in at a turn boundary, i.e., between two consecutive actions of the agent, so running episodes are never interrupted, and each swap costs one re-read of the cached context.
Consequently, an adapter goes live within tens of seconds of being sent, while the tier keeps generating experience and the shared link carries only small packages.

\textbf{Step 4. Frozen-Grid Slow Lane:}
When the adapter saturates or starts to act differently on different bases, \sys merges it into each tier's base model through the slow lane.
The learner requantizes the merged weights on the tier's frozen grid.
With the grid kept fixed, only the codes whose values actually cross a rounding boundary flip, and the delivery service sends just these flipped codes with their positions instead of the full model.
Additionally, engines with in-place weight updates patch the codes directly, while ahead-of-time compiled engines rebuild in the background as the old engine keeps serving.
\rev{At every merge, the twin compares the policy on the frozen grid with that on a freshly fitted grid, and the grid is refit, with a full requantization, only if the two differ by more than a quarter of the divergence that the tier's format alone causes; none of the \RefitChecks merges in our main runs met this criterion.}

\textbf{Step 5. Headroom Scheduling and Watchdog:}
A controller schedules the updates of each tier by its headroom, i.e., the time left before the tier's divergence from the learner, beyond the part its format explains, reaches the trust-region limit.
The controller computes the headroom as the remaining margin divided by the current growth rate of this divergence, and starts the fast lane once the headroom falls below \rev{1.2 times the tier's measured adapter delivery time plus one learner step, the interval at which the controller decides.}
\rev{The limit is four times the median divergence between consecutive versions of the learner's policy, measured once in a short calibration run, and neither setting is tuned per tier or per link.}
\rev{For example, at step 68 of one testbed run, an INT4 tier had \ExHead of headroom, while its adapters had been going live in \ExTfast and a learner step took \ExStepS; as \ExHead is below 1.2 times \ExTfast plus \ExStepS, i.e., \ExThr, the controller sent the adapter at once, and it went live \ExLive later.}
A slower link or tier thus starts the delivery earlier.
A watchdog guards this process: it compares the log-probabilities reported by each engine with those of its twin, and when their gap jumps, for example because block scales are read in the wrong 8-bit floating-point variant, it isolates the tier and rolls it back to its last good version.

Therefore, unlike the conventional pipelines, \sys trains on twins of the policies the tiers actually run, ships an adapter only when a tier's headroom runs low, and sends only flipped codes at merges.

\section{Case Study: Self-Improving Multimodal Agents on an Edge--Cloud Testbed}\label{sec:casestudy}
\begin{figure*}[t!]
\centerline{\includegraphics[width=\textwidth]{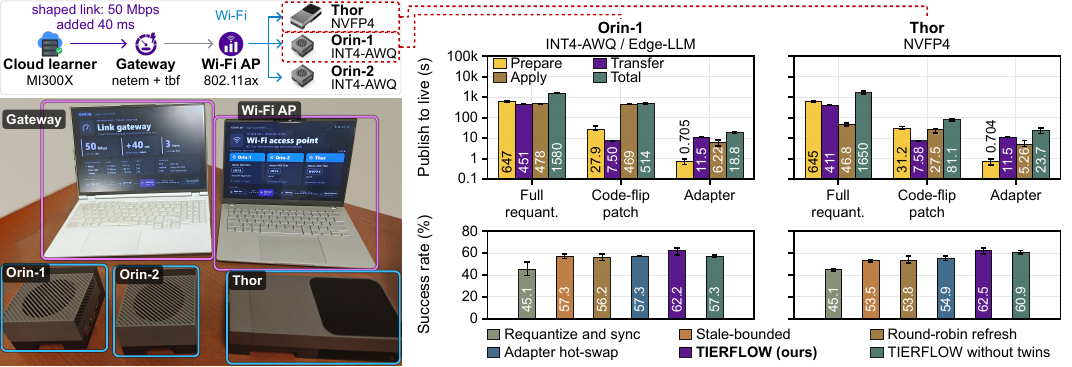}}
\caption{Our edge--cloud testbed, the publish-to-live time of one update, and the success of each pipeline. Left: its topology (top) and a photo of the on-site devices (bottom), where two laptops act as the gateway and the access point. Right: for Orin-1 and Thor, the median time of each stage for three kinds of updates (top, log scale; Total also includes waiting for the shared link) and the success rate of the five pipelines and of \sys without twins (bottom; mean over three seeds, two for the latter); error bars span the 10th to 90th percentiles, or the minimum to the maximum for fewer than ten values.}
\label{fig:testbed}
\end{figure*}
In this section, we evaluate \sys on an edge--cloud testbed with self-improving multimodal agents.

\subsection{Testbed and Setup}\label{sec:testbed}
Following the MobileGym app simulator~\cite{Wu2026EMNLP}, we consider a multimodal agent built on Qwen3-VL-4B running on two Jetson AGX Orin modules and one Jetson AGX Thor.
The primary objective is to complete more app tasks on each device as the agent keeps learning.
To achieve this, the three tiers send experience to a learner on an AMD MI300X graphics processing unit (GPU) over a link shaped to 50~Mbps with 40~ms of added delay.

Although the tiers share one link, they differ in format and engine: Orin-1 and Orin-2 run INT4 weights~\cite{Lin2024MLSYS} with TensorRT Edge-LLM and vLLM, respectively, and Thor runs 4-bit floating-point NVFP4 weights~\cite{Alvarez2025BLOG} with vLLM.
We define an update's publish-to-live time as the time from its publication until a tier runs it.
This time covers preparation at the learner, link queuing and transfer, and loading, rebuilding, or swapping at the tier.

We measure learning stability with the effective sample ratio, alongside the success rate.
Specifically, the effective sample ratio measures how much of a batch stays useful after each sample is reweighted from the tier's executed policy to the learner's policy; it equals one when the two policies match.
By computing these weights against one common reference, the learner's 16-bit model, we can compare stability across pipelines that correct their updates differently.
All pipelines share the base model, adapter rank, learning recipe, task pool, seeds, link, and time budget, and differ only in how they learn from and deliver to the tiers.

\subsection{Results}\label{sec:results}
For the considered scenario, \sys keeps one twin per tier on the learner's GPU and runs both lanes over the shared link.
The twins decode the edge formats on that GPU and fill in the log-probabilities that Edge-LLM does not report.
\rev{Each twin occupies about as much as its tier's low-bit model, \TwinMem here, and scoring a batch on the twins takes \TwinScore per learner step, against \BFScore for the 16-bit recomputation that it replaces; the memory grows with the number of tiers, not of devices.}
Specifically, the fast lane unicasts the adapter once a tier's headroom runs low, and each merge\rev{, at most 40 learner steps after the previous one,} sends a code-flip patch, which vLLM applies in place and Edge-LLM through a background rebuild.

\textbf{1) Baselines:} The baselines are four conventional pipelines, i.e., requantize-and-sync, stale-bounded~\cite{Song2026NEURIPS}, round-robin refresh~\cite{Wang2026ARXIVa}, and adapter hot-swap, all training the learner's 16-bit model with truncated importance weights.
Specifically, the first three ship full requantized models after every step, once a tier lags four versions behind, or at most every ten steps per tier.
Adapter hot-swap sends the adapter after most steps and merges it into a newly requantized base every 40 steps.

\textbf{2) Metrics:} The learning metrics are the success rate judged by the MobileGym checker and the share of learner steps in which all three tiers keep an effective sample ratio of at least 0.7.
The delivery metrics are the publish-to-live time of each update and the bytes each tier receives per learner step.

\textbf{3) Protocol:} The learner runs GRPO on a rank-16 adapter, with one group of eight episodes per tier in each learner step.
Each run lasts 120 learner steps or six hours, whichever comes first, and is repeated with three random seeds.
Every 20 learner steps, each tier runs 48 held-out episodes with greedy decoding under the policy it executes at that moment.
The reported success rate averages the last two evaluation points within the first four hours, so every pipeline gets the same wall-clock time.
\rev{By then, \sys and the other three baselines have completed \StepsFourH learner steps, so their rates average the evaluations at steps 80 and 100; requantize-and-sync, which waits for every tier to load each full model, has completed \StepsSync steps, so its rate is that of its only evaluation, at step 0.}

Fig.~\ref{fig:testbed} shows our testbed and, for Orin-1 and Thor, how the publish-to-live time of one update splits into preparation, transfer, and application.
It shows that a full requantized model takes tens of minutes to go live on both tiers, whereas an adapter goes live in about 20 seconds, \OrinLag faster on Orin-1, and a code-flip patch falls in between, taking longest on Orin-1, whose engine must be rebuilt.
The reason is that a full model must be requantized, sent as gigabytes over the shared link, and reloaded or rebuilt, while an adapter or a code-flip patch crosses the link in seconds and is swapped in at a turn boundary.

\begin{figure}[t!]
\centering
\includegraphics[width=\columnwidth]{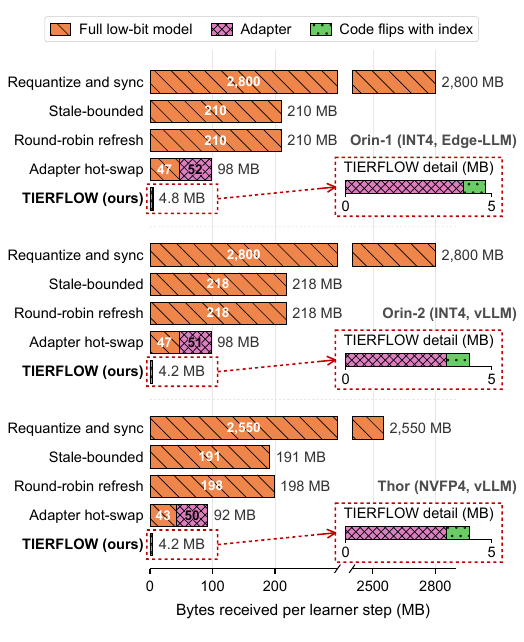}
\caption{Testbed results: bytes that each tier receives per learner step under the five pipelines, split by payload. Totals are at the bar ends; the axis is broken to fit requantize-and-sync, and the dashed insets show the bars of \sys on a 0--5~MB scale. \rev{The upload of experience, \UplinkRange per tier and step under every pipeline, is not drawn.}}
\label{fig:bytes}
\end{figure}
In the training stage, Fig.~\ref{fig:bytes} compares the bytes each tier receives per learner step under the five pipelines, averaged over three seeds.
It shows that \sys sends the fewest bytes to every tier, and its total over the three tiers is \AirtimeSave smaller than that of round-robin refresh.
Furthermore, although adapter hot-swap also uses adapters, it still sends \AirtimeSaveHot as many bytes as \sys, as it ships an adapter after most steps and a full requantized model at every merge.
This is due to the two lanes of \sys: the headroom controller ships an adapter only when a tier needs it, and the frozen grid reduces each merge to its flipped codes.
\rev{When fixed schedules time every update, i.e., an adapter after nearly every step, a merge every 30 steps, and a grid refit every 90, the bytes grow \NoCtrlBytes while success rises by only \NoCtrlSucc over two seeds.}
\rev{Counting both directions, the link carries \BiTierflow per learner step under \sys, of which \BiUp is uploaded experience, against \BiHot under adapter hot-swap, \BiStale under stale-bounded synchronization, \BiRR under round-robin refresh, and \BiSync under requantize-and-sync.}

Next, in the evaluation stage, \sys achieves the highest success rate of the five pipelines on every tier (bottom of Fig.~\ref{fig:testbed}), \SuccTierflow on average, \SuccGain above the strongest baseline, adapter hot-swap (paired bootstrap 95\% confidence interval: \SuccGainCI).
\rev{On Orin-2, which the figure omits, \sys reaches \SuccOtwo, against \SuccOtwoHot for adapter hot-swap, the best of the four baselines, and it ends within \OrinPairGap of Orin-1, its INT4 counterpart on another engine.}
Learning also stays stable: although each tier receives an adapter only about every \AdapterEvery learner steps, every tier keeps an effective sample ratio of at least 0.7 in \ESSBand of learner steps, against \ESSBandBase under stale-bounded synchronization.
Without twins, i.e., with ratios computed against the 16-bit model, \sys loses \NoTwinLoss on average over the same two seeds, most on the INT4 tiers.
\rev{Over these seeds, removing the frozen grid, i.e., requantizing afresh at every merge, costs \NoGridLoss, raises the bytes \NoGridBytes, and lowers the share of learner steps in which every tier stays at or above 0.7 from \ESSBand to \NoGridESS; removing the adapter lane costs \NoLaneLoss; and equal weights widen the gap between the best and the worst tier from \TierGapWt to \TierGapEq.}
\rev{Under the fixed schedules above, which ship adapters at least as often as adapter hot-swap, \sys still scores \SameCadenceGain above that baseline, so its success gain comes mainly from the twins and the frozen grid, while headroom timing saves the traffic.}

To examine robustness, \sys, adapter hot-swap, and round-robin refresh are rerun with one seed on two degraded links, one at 10~Mbps and one with 150~ms of added delay and 2\% packet loss, and \sys with three kinds of injected numerical faults.
At step 60, \sys stays within \LinkRobust of the main link, whereas the two baselines lose \LinkDropBase, and its watchdog flags every fault in the same learner step.
\rev{On the same seed, halving the trust-region limit raises the bytes \LimHalfBytes and doubling it lowers them by \LimDoubleCut, while success stays at or above that at the calibrated limit. When the link drops from 50 to 10~Mbps between steps 40 and 80, adapters go live in \StepDropLive during the drop, against \StepMainLive on the main link, and every tier keeps an effective sample ratio of at least 0.7 in every learner step.}
Moreover, on simulated tiers with four formats and five lags, a tier's average success gain over training follows a single curve of its average divergence from the learner (coefficient of determination \IsoRsq), so one trust-region limit can serve every format tested.

\section{Future Directions}\label{sec:future}
\subsection{Sustainable and Energy-Efficient Self-Improvement}\label{sec:fd-energy}
As self-improving agents move onto battery-powered phones, vehicles, and robots, the energy spent on self-improvement becomes a cost every edge deployment must budget.
Energy could enter the headroom controller, so that a tier on battery tolerates a larger divergence before its next update, while a charging tier is updated first.
Energy harvesting with simultaneous wireless information and power transfer~\cite{Xing2025ACR} could supply part of this budget, and energy-efficient network switches~\cite{Pan2023SCIS} could reduce what delivery spends.

\subsection{Cross-Vendor Collaboration and Standardization}\label{sec:fd-standard}
As self-improving agents spread across chips and inference engines from different vendors, it will become increasingly important to standardize how engines accept updates.
Collaboration among chip vendors, engine developers, and model providers will also be essential to agree on how each low-bit format is decoded, since misreading one variant as another silently changes the executed policy.
Since every engine accepts its updates over the network, the delivery path also needs protection, and learning-based defenses for mobile edge computing, such as multi-agent RL in a Stackelberg security game~\cite{Ding2026ICNC}, offer a starting point.

\subsection{Combined With Emerging Low-Precision Formats}\label{sec:fd-formats}
Modern edge hardware increasingly supports new low-precision formats, such as microscaling formats with shared block scales, beyond the integer formats of earlier neural processors.
As fleets grow from a few tiers to thousands of phones, delivering every update to each device separately becomes costly.
Future research should extend tier twins to these formats and to multicast updates to devices that share a format and version.
Learning-based resource allocation, such as transformer-based allocation in multi-carrier non-orthogonal multiple access systems~\cite{Dong2026TCCN}, could help schedule such multicast deliveries.

\section{Conclusion}\label{sec:conclusion}
In this article, we have introduced self-improving artificial intelligence (AI) agents on heterogeneous edge--cloud hardware, covering learning and delivery techniques and their applications.
Following this, we have proposed \sys, a precision-aware framework that uses tier twins and frozen grids to train on the policy each tier executes and to ship only what has changed.
To examine the framework, we have conducted a case study of self-improving app agents on an edge--cloud testbed with three heterogeneous tiers.
Our testbed results have validated that \sys raises success on every tier while sending the fewest bytes per learner step.
Finally, we have outlined open research directions in this field.

\section*{Acknowledgment}
This work was supported in part by the South Dakota Board of Regents Competitive Research Grant (CRG) Program and in part by the South Dakota State University Research, Scholarship and Creative Activity (RSCA) Challenge Fund.

This work used resources provided through allocation CIS261777 from the Advanced Cyberinfrastructure Coordination Ecosystem: Services \& Support (ACCESS) program, which is supported by U.S.~National Science Foundation grants \#2138259, \#2138286, \#2138307, \#2137603, and \#2138296.

The device images in the topology of Fig.~\ref{fig:testbed} are from NVIDIA, and the icons in Figs.~\ref{fig:overview} and~\ref{fig:testbed} are by Freepik, Magnific, zero\_wing, and afif fudin from Flaticon.

\bibliographystyle{IEEEtran}
\bibliography{bib/refs}

\end{document}